\documentclass[conference]{IEEEtran}

\usepackage{amsmath,amssymb,bm}
\usepackage{booktabs}
\usepackage{cite}
\usepackage{graphicx}
\usepackage{float}
\usepackage{capt-of}
\usepackage[hidelinks]{hyperref}

\title{Perception-Driven Control Barrier Functions via Geometric Interaction Decomposition}

\author{
\IEEEauthorblockN{Yiqing Fan and John T. Wen}
\IEEEauthorblockA{
Department of Electrical, Computer, and Systems Engineering\\
Rensselaer Polytechnic Institute\\
Troy, NY, USA
}
}

\begin{document}

\maketitle

\begin{abstract}
For mobile manipulators operating in geometrically crowded workspaces,
perception-driven control barrier functions (CBFs) face a representation
problem: dense point clouds produce many redundant constraints, while
nearest-sample representations can switch between nearby surfaces. Our design
is motivated by explicit geometry, where a corner represented by separate
surface primitives naturally suggests distinct geometric interactions. We
present Geometric Interaction Decomposition CBF (GID-CBF), which seeks to
recover analogous interaction-level structure from sampled geometry. GID-CBF
detects locally coherent interaction basins and constructs one compact
safety-filter row
from each basin without explicit object segmentation or primitive fitting.

We evaluate GID-CBF on a real Kinova Jaco2 manipulator using a fixed,
depth-derived corner scene, with nearest-point, top-\(\bm{2}\), top-\(\bm{3}\), and
all-points references under the same control protocol. The all-points method
uses \(\bm{2647}\) active rows, whereas GID-CBF uses \(\bm{2.04}\)
rows on average. Its P95 commanded joint-velocity variation is
\(\bm{2.77\,\mathrm{deg/s}}\), compared with \(\bm{1.15\,\mathrm{deg/s}}\)
for all-points and \(\bm{31.37}\)--\(\bm{57.24\,\mathrm{deg/s}}\)
for nearest and top-\(k\) references. GID-CBF therefore provides a compact
intermediate representation between dense pointwise constraints and unstable
nearest-sample selection.
\end{abstract}


\section{Introduction}

Real-world mobile manipulation often operates near walls, shelves, tables, and
cluttered fixtures, where safety filtering must account for multiple nearby
structures \cite{zheng2025mobile}. We study this arm--environment safety
representation as a component of mobile manipulation, using a fixed-base
real-sensor benchmark. CBF-based safety filters provide the underlying
mechanism for enforcing geometric constraints \cite{ames2017cbf,morton2025oscbf}.

Our motivation comes from prior real-robot CBF deployments using explicit
environment geometry, illustrated in Fig.~\ref{fig:explicit_use_case}.
Distinct geometric primitives provide the safety filter with explicit
interaction structure; this prior deployment is a motivating use case, not a
baseline or part of the present corner benchmark.

\begin{center}
    \includegraphics[width=0.92\columnwidth]{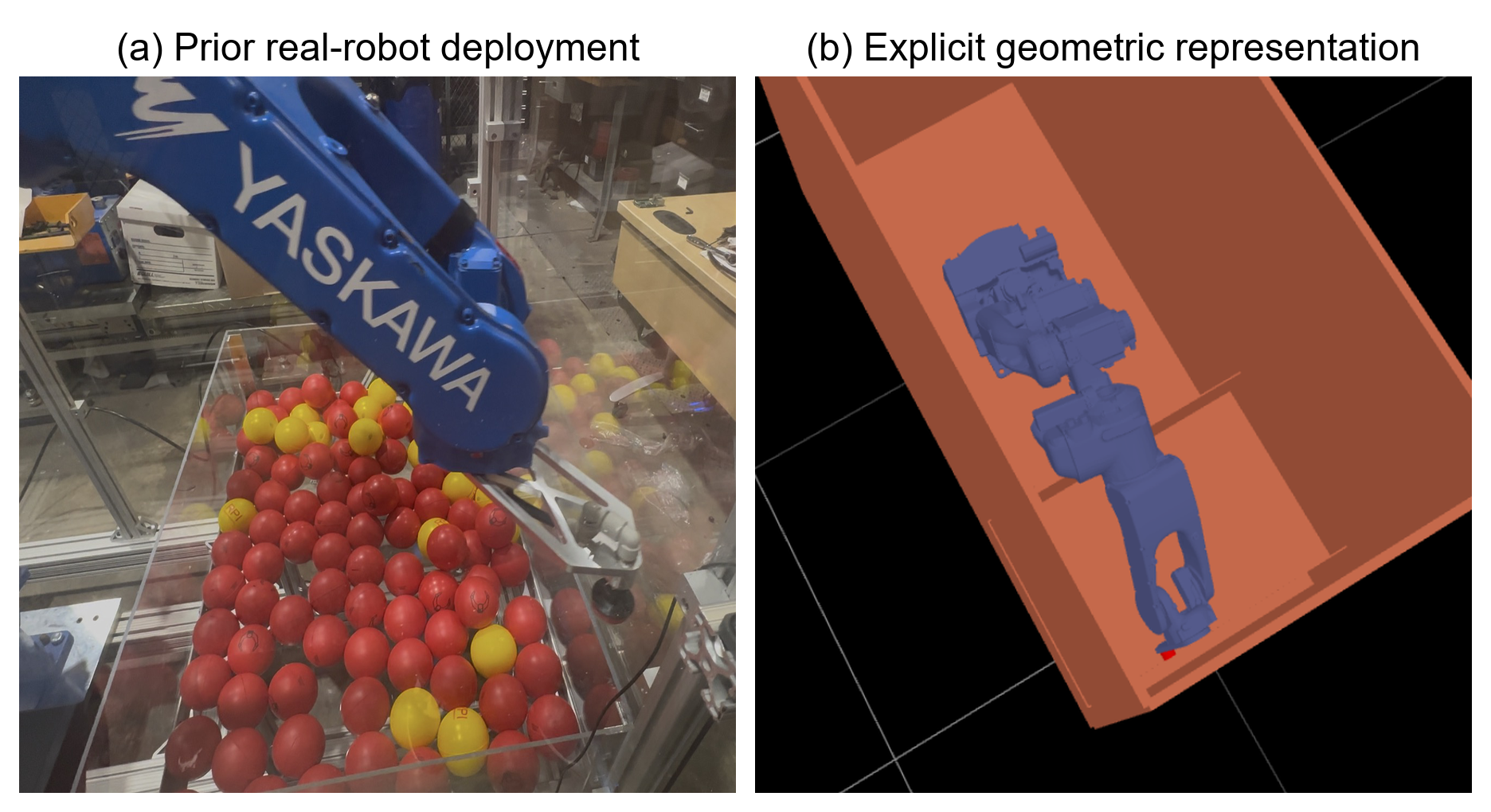}
    \captionof{figure}{Prior explicit-geometry CBF deployment. (a) Real-robot
    manipulation in a structured workspace. (b) Corresponding geometric
    representation used by the safety filter. These examples motivate the
    interaction-level representation studied in this work.}
    \label{fig:explicit_use_case}
\end{center}

In an explicit-geometry setting, a corner modeled by separate surface
primitives naturally suggests distinct geometric interactions. Point-cloud
perception preserves samples but removes this explicit decomposition. Recent
safety-filtering approaches have also constructed
barrier representations directly from point clouds, occupancy maps, or
perception-derived smooth fields
\cite{dai2024pointcloud,bahati2025poisson,wilkinson2026psf}. A nearest-point
representation is compact, yet its selected geometric interaction can switch
between distinct nearby surfaces; we refer to this failure mode as
\emph{interaction switching}. An all-points representation retains dense
sampled geometry but couples the number of CBF rows to perception density,
while fixed top-\(k\) still selects individual samples rather than
interactions.

GID-CBF seeks to recover, from sampled geometry, the interaction-level
structure that explicit geometric models provide directly. It detects locally
coherent interaction basins and constructs one CBF row from each basin. An
interaction basin is a locally coherent region associated with one distinct
geometric interaction; it does not require explicit object segmentation or
primitive fitting. We evaluate this representation on a fixed real-sensor
corner scene with a Kinova Jaco2, using the same scene and control protocol for
nearest-point, top-\(k\), all-points, and GID-CBF references.

The main contributions of this work are:

\begin{enumerate}
    \item \textbf{A geometric interaction decomposition for perception-driven CBFs} that recovers multiple locally coherent interactions from dense point-cloud geometry.
    \item \textbf{A compact interaction-basin CBF representation} that maps each geometric interaction to one safety-filter row, reducing the direct dependence of constraint dimension on raw point-cloud density.
    \item \textbf{A real-sensor evaluation} in a fixed-scene near-structure
    configuration examining interaction switching, representation compactness,
    computational cost, and downstream joint-velocity commands.
\end{enumerate}

\section{Problem Formulation}

Consider an \(n\)-DoF robotic manipulator with configuration \(q\in\mathbb{R}^n\) and velocity command
\[
\dot q = u.
\]

Let the robot body be approximated by a collection of geometric primitives or sampled surface elements indexed by \(r\). For a robot element, let \(p_r(q)\in\mathbb{R}^3\) denote the corresponding Cartesian query location and \(J_r(q)\) its Jacobian,
\[
\dot p_r = J_r(q)u.
\]

The environment is assumed to be static but geometrically unknown a priori.
In the current setting, it is represented by depth-derived point-cloud
observations that are converted into a local geometric representation for
safety filtering.

For each robot query element, define a safety function
\[
h_r(q)=d_r(q)-d_{\mathrm{safe}},
\]
where \(d_r\) denotes the distance between the robot element and the perceived environment and \(d_{\mathrm{safe}}>0\) is a prescribed safety margin.

For a differentiable local distance representation, let
\(n_r=\nabla_{p_r}d_r\) denote the distance gradient with respect to the robot
query position. The first-order barrier condition is
\[
\dot h_r
=
n_r^\top J_r(q)u.
\]

A standard zeroing CBF condition is therefore
\[
n_r^\top J_r(q)u+\alpha(h_r)\ge 0,
\]
where \(\alpha\) is an extended class-\(\mathcal K\) function
\cite{ames2017cbf}.

The central problem addressed in this work is the perception-to-safety
representation. Given a local set of perceived surface samples
\[
\mathcal P_r=\{x_1,\ldots,x_M\},
\]
we seek a representation that maps dense perceived geometry to a compact set
of interaction-level CBF constraints, with the number of constraints governed
by local geometric interaction structure rather than raw point-cloud density.
The desired representation should reduce sensitivity to sample-level
interaction switching while preserving distinct nearby interactions with a
compact number of CBF rows.

\section{Geometric Interaction Decomposition}

\paragraph{Atlas reduction and interaction seeds.}
For each robot query element, nearby point-cloud samples are mapped to a fixed
capsule-relative atlas with local cell adjacency. Each visible cell \(c\)
retains the closest assigned sample and its geometric quantities,
\[
\xi_c=(d_c,n_c,p_c),
\]
where \(d_c\) is the cell distance, \(n_c\) is the associated distance
gradient, and \(p_c\) is the capsule application position. The retained
geometry and capsule kinematics define the projected cell row, where
\(J_c(q)\) is the linear-velocity Jacobian of \(p_c\):
\[
r_c=n_c^\top J_c(q).
\]

Local minima on the query-relative distance atlas provide candidate
interaction seeds. Each local direction searches within a bounded horizon for
its first visible cell. Let \(\mathcal H(s)\) denote the set of first visible
directional neighbors of a visible cell \(s\).
The original seed set \(\mathcal S_0\) contains cells satisfying
\[
d_s\leq\min_{c\in\mathcal H(s)}d_c
\;+\varepsilon_{\mathrm{min}}.
\]
Missing directions contribute no finite neighbor; if none is found, the cell
remains a seed.

\paragraph{Distance-persistent interaction basins.}

Starting from each original seed \(s\), the method expands through connected
visible atlas cells satisfying the seed-relative persistence condition
\[
\left|d_c-d_s\right|\leq\varepsilon_{\mathrm{band}}.
\]
This distance band recovers locally coherent support around each candidate
interaction rather than retaining only a few independently closest samples.
Neighboring expanded cells \(c,c'\) remain connected when
\[
\left|d_c-d_{c'}\right|\leq\varepsilon_{\mathrm{band}}.
\]
The union of the expanded supports is partitioned into connected components
under this adjacency rule, yielding
\(\mathcal B_1,\ldots,\mathcal B_K\).

\paragraph{Basin CBF rows.}

Let the original seeds contained in basin \(\mathcal B_i\) be
\[
\mathcal S_i^0=\mathcal S_0\cap\mathcal B_i.
\]
Using these seeds, define the basin barrier by
\[
d_i^{\min}=\min_{s\in\mathcal S_i^0}d_s,
\qquad
h_i=d_i^{\min}-d_{\mathrm{safe}}.
\]
The barrier uses the closest seed, whereas the row is aggregated within the
same interaction basin. For
each \(s\in\mathcal S_i^0\), a basin-restricted atlas neighborhood
\(\mathcal L_i(s)\) is used to form
\[
r_{i,s}^{\mathrm{local}}
=
\sum_{c\in\mathcal L_i(s)}w_{sc}r_c,
\qquad
\sum_{c\in\mathcal L_i(s)}w_{sc}=1.
\]
We use normalized Gaussian weights over a small basin-restricted atlas
neighborhood. If a basin contains multiple original seeds, their local rows
are averaged:
\[
\bar r_i
=
\frac{1}{|\mathcal S_i^0|}
\sum_{s\in\mathcal S_i^0}r_{i,s}^{\mathrm{local}}.
\]
The resulting basin produces one CBF row. The aggregated row is a local
smoothing approximation rather than the exact
derivative of \(h_i\); formal forward-invariance guarantees for this
construction are left for future work.

\paragraph{Safety filter.}

The safety filter solves
\[
u^*
=
\arg\min_u
\frac12
\|u-u_{\mathrm{nom}}\|_W^2
\]
subject to
\[
\bar r_i u
+
\alpha(h_i)
\ge 0,
\qquad
i=1,\ldots,K,
\]
together with joint-velocity, joint-limit, and other robot-specific
constraints, where \(W\succ0\). One CBF row is generated per recovered basin.

\section{Experimental Evaluation}

\subsection{Experimental Setup}

We evaluate the representations using a real Kinova Jaco2 manipulator and an
Azure Kinect. The camera is temporarily mounted on the manipulator to acquire
a single depth snapshot of a corner formed by two intersecting planar
surfaces. After acquisition, the camera is removed and the depth snapshot is
converted to a point cloud and filtered to \(2647\) points, with all geometry
expressed in the mobile-base body frame. The mobile base and
environment remain fixed while the recorded point cloud is used as the scene
representation. This
protocol preserves real sensor-derived geometry while isolating the
geometry-to-constraint representation from online sensing, localization, and
camera-motion effects.

\begin{center}
    \includegraphics[width=\columnwidth]{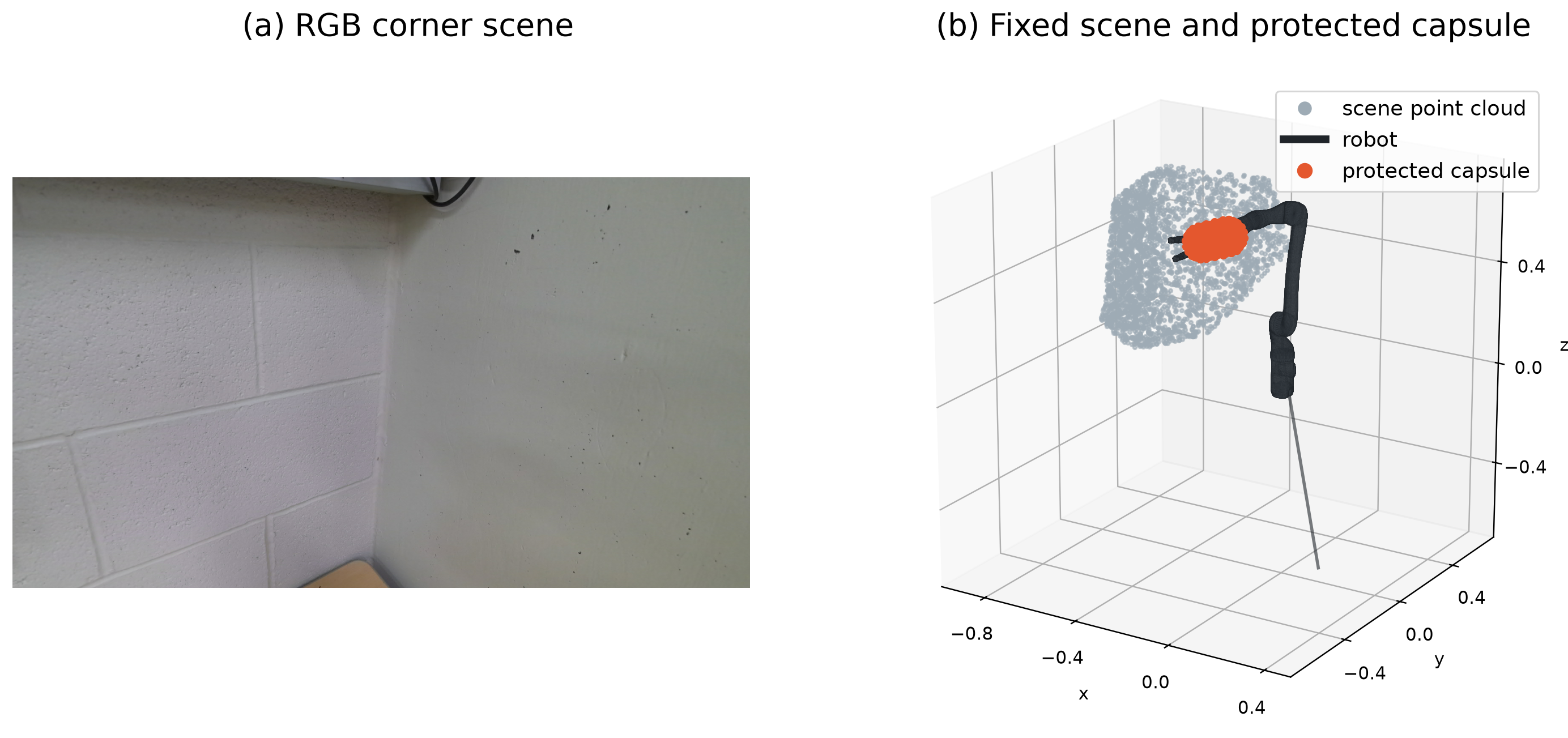}
    \captionof{figure}{Real corner benchmark. (a) RGB view of the two-surface
    corner. (b) Fixed \(2647\)-point scene with the protected end-effector
    capsule.}
    \label{fig:corner_setup}
\end{center}

Only the end-effector capsule is protected in this benchmark; the remaining
manipulator links are not included in the evaluated CBF representation.

Every trial starts from the same verified robot configuration restored by a
reset procedure. The nominal Cartesian target is placed behind the corner,
inside the obstructed region, so it is not intended to be reached; instead,
the nominal controller persistently drives toward the environment and keeps
the CBF safety filter active. The safety distance is
\(d_{\mathrm{safe}}=0.05\) m and the linear class-\(\mathcal K\) function is
\(\alpha(h)=2h\). Five
representations are evaluated with five repeated trials each, using an
\(8\)-s benchmark horizon. The methods
share the same full \(2647\)-point scene, initial state, nominal controller
and target, robot model, capsule geometry, command limits, CBF parameters,
JAX-based QP backend, and fallback/recovery logic; no representation-specific
point-cloud prefilter is applied before selection.

Velocity commands are issued at \(100\) Hz, and state feedback is available
at approximately \(100\) Hz with occasional missing intervals; the safety
computation uses the latest available state for all methods. The evaluated
GID-CBF parameters are
\(24\) azimuth sectors, \(12\) elevation bands,
\(\varepsilon_{\mathrm{min}}=0.001\) m,
\(\varepsilon_{\mathrm{band}}=0.004\) m, a first-visible search horizon of
\(10\) cells, a local radius of \(2\) cells, and Gaussian width \(1.25\)
atlas-cell units, fixed across trials.

\subsection{Compared Representations and Metrics}

We compare nearest-point and top-\(k\) representations with \(k\in\{2,3\}\),
the all-points representation, and GID-CBF. Nearest-point and top-\(k\)
construct independent CBF rows from the selected closest samples, whereas
all-points uses one CBF row for every scene point. GID-CBF constructs one row
per recovered interaction basin.

We report four primary quantities. Constraint compactness is measured by the
number of active CBF rows. Temporal command variation between consecutive
recorded commanded joint-velocity samples is computed as
\[
\Delta u_k=\left\|u_k-u_{k-1}\right\|_2.
\]
The final recordings are sampled at approximately \(100\) Hz, with occasional
missing intervals, so \(\Delta u_k\) is defined only between adjacent samples
within the same trial. We report its \(95\)th percentile. Fallback frequency is
the number of recorded samples entering the common recovery path divided by the
total number of recorded samples; all methods use the same recovery logic.
Finally, we report the minimum signed capsule-to-scene clearance,
corresponding to the runtime's analytic capsule-point signed clearance. For a
scene point \(p\), this quantity is the distance to its closest point on the
capsule centerline minus the capsule radius, minimized over all scene points:
\[
d_{\mathrm{cap\text{-}scene}}=\min_{p\in\mathcal{P}}
\left(\lVert p-\Pi_C(p)\rVert_2-r\right).
\]
Thus, \(d_{\mathrm{cap\text{-}scene}}<0\) indicates geometric penetration of
the scene point into the capsule, whereas \(0\leq d_{\mathrm{cap\text{-}scene}}
<d_{\mathrm{safe}}\) indicates a positive clearance below the prescribed
safety margin.
Adjacent-sample differences are computed within each trial and pooled across
the five trials; fallback rate and row count are computed over all recorded
samples; minimum clearance is the global minimum over all five trials.
Control computation time and QP solve time are treated as secondary runtime
measures.

\subsection{Results}

\begin{table}[t]
    \centering
    \caption{Five-trial comparison of active rows, P95 command variation,
    fallback rate, and minimum geometric signed capsule-to-scene clearance.}
    \label{tab:quantitative-results}
    \scriptsize
    \resizebox{\columnwidth}{!}{%
    \begin{tabular}{lrrrr}
        \toprule
        Method & Mean rows & P95 \(\Delta u\) (deg/s)
        & Fallback (\%) & Min clearance (m) \\
        \midrule
        Nearest & 1.00 & 31.37 & 0.00 & -0.0597 \\
        Top-2 & 2.00 & 50.33 & 3.21 & -0.0598 \\
        Top-3 & 3.00 & 57.24 & 8.50 & -0.0598 \\
        All-points & 2647.00 & 1.15 & 0.00 & 0.0483 \\
        GID-CBF & 2.04 & 2.77 & 0.00 & 0.0435 \\
        \bottomrule
    \end{tabular}}
\end{table}

\paragraph{Compactness and command variation.}
GID-CBF reduces the active constraint representation from \(2647\) pointwise
rows to \(2.04\) rows on average, with at most four rows in the recorded
trials. Its \(95\)th-percentile temporal command variation is
\(2.77\,\mathrm{deg/s}\), substantially below nearest-point and fixed
top-\(k\) alternatives at \(31.37\), \(50.33\), and \(57.24\,\mathrm{deg/s}\),
respectively. The dense all-points reference remains the lowest-variation
representation at \(1.15\,\mathrm{deg/s}\). Fixed top-\(k\) does not reduce
command variation in this benchmark: top-2 and top-3 exhibit larger
\(95\)th-percentile variation than nearest-point. In the two-surface corner,
the mean of \(2.04\) rows is consistent with approximately two local geometric
interactions, without explicit plane or object segmentation; up to four basins
occur in the recorded trials.

\paragraph{Fallback behavior and clearance.}
Nearest-point, all-points, and GID-CBF record no fallback samples, whereas
top-2 and top-3 enter recovery in \(3.21\%\) and \(8.50\%\) of samples.
All-points and GID-CBF maintain minimum geometric clearances of
\(0.0483\,\mathrm{m}\) and \(0.0435\,\mathrm{m}\), respectively; the latter
corresponds to a
\(6.5\,\mathrm{mm}\) shortfall from the prescribed \(0.05\,\mathrm{m}\) margin
without geometric penetration. In contrast, the negative clearances of
nearest-point and top-\(k\) indicate penetration under the same capsule-point
metric. Thus, GID-CBF's low command variation is not attributable to frequent
recovery.

\paragraph{Runtime.}
Runtime measurements were collected on an AMD Ryzen 7 8845HS CPU without GPU
acceleration, with all methods using the same runtime environment. The median
QP solve time is \(1.07\,\mathrm{ms}\) for GID-CBF versus
\(3.44\,\mathrm{ms}\) for all-points, while median end-to-end computation is
\(4.57\,\mathrm{ms}\) versus \(5.69\,\mathrm{ms}\). The smaller end-to-end
gain reflects atlas decomposition and row-aggregation overhead, so the primary
computational benefit in this implementation is reduced QP burden.

\paragraph{Temporal behavior.}
A single common trial index, Trial 5, was selected for all plotted methods
using a combined criterion based on proximity to each method's five-trial
median of the trial-level P95 \(\Delta u\). This selection affects only the
representative trajectories in Fig.~\ref{fig:joint_velocity} and not the
five-trial statistics reported in Table~\ref{tab:quantitative-results}.

\begin{center}
    \includegraphics[width=\columnwidth]{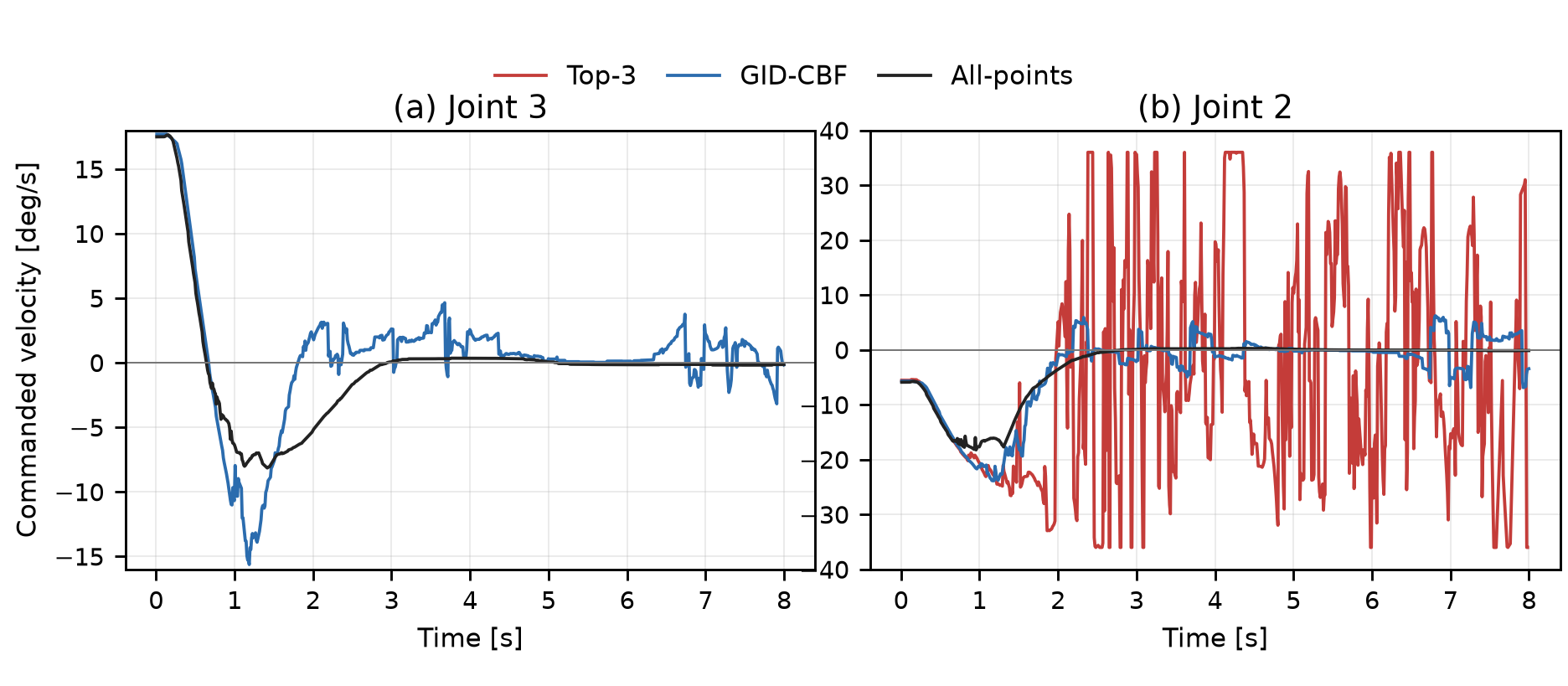}
    \captionof{figure}{Representative commanded joint-velocity trajectories from trial
    5. (a) Joint 3 compares GID-CBF with the dense all-points reference,
    revealing residual temporal variation in GID-CBF. (b) Joint 2 shows the
    substantially larger command variation of fixed top-3 relative to GID-CBF
    and all-points.}
    \label{fig:joint_velocity}
\end{center}

Figure~\ref{fig:joint_velocity}(a) shows that GID-CBF does not exactly
reproduce the dense all-points trajectory and retains residual temporal
variation. Panel (b) shows that this variation remains substantially smaller
than the large abrupt command changes observed with fixed top-3. For GID-CBF,
portions of the residual variation coincide with changes in the logged
frame-wise basin count, although the current logs do not resolve complete
basin identities.

\section{Discussion and Limitations}

The results indicate that increasing sample count alone does not resolve
temporal instability: fixed top-\(k\) remains highly variable, whereas
GID-CBF changes the representation unit from selected samples to local
geometric interactions. GID-CBF is nevertheless a compactness--fidelity
tradeoff rather than an exact replacement for all-points: it reduces row count
and QP cost while retaining more temporal variation and a small margin
shortfall.

The finite atlas and threshold-based basin construction are discrete, so
continuous robot motion can cross cell or persistence boundaries and change
the compact representation discontinuously. The implementation also recomputes
basins independently at each frame without explicit temporal correspondence.
These effects are plausible contributors to the remaining temporal variation,
although the present logs do not establish causality. The sensitivity of the
reported implementation parameters to scene scale, point density, and sensing
noise has not yet been systematically characterized.

The evaluation uses one fixed real-sensor corner scene, a recorded point cloud,
and a single protected end-effector capsule with a fixed mobile base. Thus,
online perception, moving-base operation, full-body coverage, and broader
geometry families remain unevaluated; these choices isolate the
geometry-to-constraint representation and closed-loop safety filtering.

\section{Conclusion}

We presented Geometric Interaction Decomposition CBF (GID-CBF), a framework for
constructing compact CBF constraints from point-cloud observations. The
real-sensor benchmark supports interaction-level geometric decomposition as a
compact intermediate representation between dense pointwise constraints and
unstable nearest-sample selection, supporting a compact perception-to-safety
component for mobile manipulation near surrounding structures.

\bibliographystyle{IEEEtran}
\bibliography{references}

\end{document}